\documentclass[10pt,letterpaper]{article}
\usepackage{sage-phyrua}
\newcommand*{\reportauthors}{%
  \reportauthor{Wei~Xiao}{1,2,*}, \reportauthor{Qi~Zhang}{1,*},
  \reportauthor{Jianan~Li}{1,*}, \reportauthor{Yunfan~Zhang}{1},
  \reportauthor{Maokai~Qing}{1}, \reportauthor{Xiang~Zhang}{1},\authorbreak
  \reportauthor{Xuan~Hou}{1},
  \reportauthor{Zehui~Kong}{1,2}, \reportauthor{Yiqing~Wang}{1,3},
  \reportauthor{Jisong~Cai}{1,3}, \reportauthor{Li~Zhang}{2},\authorbreak
  \reportauthor{Yao~Mu}{1,3},
  \reportauthor{Yong~Li}{1},
  \reportauthor{Hansen~Zhong}{1,4,\ensuremath{\dagger}},
  \reportauthor{Fuxian~Huang}{1,\ensuremath{\dagger}},
  \reportauthor{Weinan~Zhang}{1,3,\ensuremath{\dagger}}}
\newcommand*{\reportaffiliation}{%
  \begin{tabular}[t]{@{}l@{\qquad}l@{}}
    \textsuperscript{1}\,Shanghai Artificial Intelligence Laboratory &
    \textsuperscript{2}\,Fudan University\\
    \textsuperscript{3}\,Shanghai Jiao Tong University &
    \textsuperscript{4}\,LighteningAGI
  \end{tabular}}
\newcommand*{\reporturl}{https://sage-physicalai.github.io/sage-phyrua/}
\newcommand*{\authornotes}{%
  \textbf{Project page}\enspace\href{\reporturl}{\reporturl}}
\makeatletter
\newcommand*{\authorfootnotes}{%
  \begingroup
    \renewcommand*{\@makefnmark}{\hbox{\small\textsuperscript{\@thefnmark}\kern.20em}}%
    \renewcommand*{\thefootnote}{*}%
    \footnotetext[1]{Equal contribution.}%
    \renewcommand*{\thefootnote}{\ensuremath{\dagger}}%
    \footnotetext[2]{Correspondence\enspace
      \href{mailto:zhonghansen@pjlab.org.cn}{zhonghansen@pjlab.org.cn},\enspace
      \href{mailto:huangfuxian@pjlab.org.cn}{huangfuxian@pjlab.org.cn},\enspace
      \href{mailto:zhangweinan@pjlab.org.cn}{zhangweinan@pjlab.org.cn}}%
  \endgroup}
\makeatother
\newcommand{\reportname}{SAGE-PhyRUA: Physical Self-Improvement for}
\newcommand{\reporttopic}{Precision Manipulation and Force Control}
\hypersetup{pdftitle={\reportname\space\reporttopic},pdfauthor={\reportauthors}}

\begin{document}
\reporttitle{\reportname\\\reporttopic}{\reportaffiliation}
\enlargethispage{2\baselineskip}
\authorfootnotes
\begin{abstract}
Robot-use agents (RUAs) enable foundation models to acquire and refine manipulation skills by writing executable code and iteratively improving it through physical interaction. However, it remains unclear whether such self-improvement can enable RUAs to perform tasks that require both precise manipulation and fine control of contact forces. We present \mbox{SAGE-PhyRUA}, a framework that enables robot-use agents to develop precision manipulation and force-control skills through physical self-improvement. We equipped the agent with a programmatic interface to control the robot, operate scientific instruments, and access multimodal feedback from the physical environment. The agent analyzed execution traces alongside its own code to diagnose failures, revise manipulation strategies, and evaluate the resulting changes through further physical experiments. By retaining and composing the skills developed across trials, the agent progressively acquired the ability to perform increasingly complex manipulation tasks. We evaluated \mbox{SAGE-PhyRUA} on a suite of long-horizon manipulation tasks in optical experiments, including device pick-and-place, screw assembly, and single-mode fiber coupling. In the third task, the optical path is sensitive to submicrometer displacements. The robot autonomously aligned the optical path by turning a manual adjustment knob with the same general-purpose parallel-jaw gripper it used for the other two tasks. In the 22-round pick-and-place series, the agent intervened 9 times in the first complete round and once in the last. In single-mode fiber coupling, mean post-release optical power increased from 1.224~mW in the first successful round to 3.467~mW in the best round, close to the manual reference of approximately 3.5~mW.

\end{abstract}

\section{Introduction}\label{sec:intro}

Recent advances in foundation models have demonstrated remarkable capabilities in embodied reasoning, spatial understanding, planning, and code generation. These capabilities have given rise to robot-use agents (RUAs), which interact with the physical world by writing and executing programs that control robots~\citep{liang2023cap}. Through repeated physical interactions, RUAs can refine their programs and accumulate reusable manipulation skills, offering a promising path toward continual self-improvement in the physical world.

Despite this potential, precision manipulation remains a significant challenge for robot-use agents. Many physical tasks require robots to coordinate highly accurate motions with fine-grained force control. Even a small positioning error can introduce unintended contact forces, displace an object, or cause an operation to fail. In long-horizon tasks, such errors can propagate across multiple stages, making recovery and subsequent operations increasingly difficult. Can RUAs develop the precision manipulation and force-control capabilities required for such tasks through physical self-improvement?

\Needspace{9\baselineskip}
Our key insight is that RUAs can translate the reasoning and code generation capabilities of foundation models into real-time sensorimotor behaviors through executable programs. While foundation models operate at relatively low inference frequencies, the programs they generate can continuously process sensory feedback and adjust robot motions and contact forces in real time. By analyzing physical feedback alongside the underlying implementation, an agent can diagnose failures, refine control strategies, and evaluate them through subsequent experiments~\citep{tan2026forca}. Over successive trials, these improvements accumulate into reusable skills that can be composed to perform increasingly complex manipulation tasks.

\begin{figure}[!t]
\centering
\includegraphics[width=\linewidth]{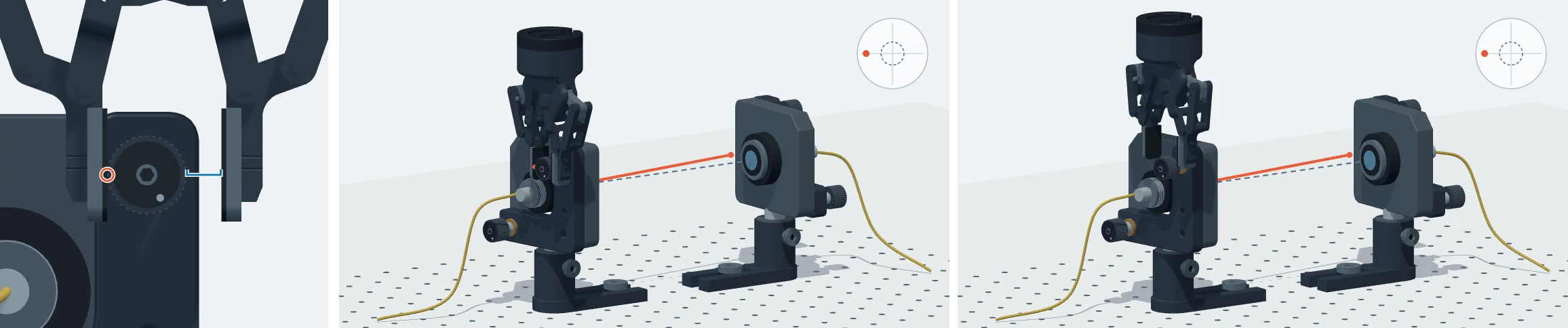}
\caption{\textbf{Precision and force control must work together.} The left finger contacts the rear knob first. As the gripper closes, it pushes the mount and shifts the spot to the left of the original optical axis (dashed line). The spot stays off-center after release. Deflection is exaggerated for visibility. The illustration uses Robotiq 2F-85 finger geometry. The experiments used a Flexiv GN01 gripper.}
\label{fig:challenge}
\end{figure}

To investigate how such capabilities emerge through physical self-improvement, we chose optical experiments as our testbed~\citep{choi2026optics}. These experiments require precise positioning and fine force control over long sequences of contact-rich operations. In single-mode fiber coupling, the optical path is sensitive to submicrometer displacements. If one finger contacts the adjustment knob first, the resulting lateral force can push the mount and deflect the beam (Figure~\ref{fig:challenge}). As it turns the knob, the robot must maintain its grip while regulating external contact forces on the order of 1~N at the mount. A gain in optical power under load can disappear when the gripper releases the knob. The optical power measured after release provides a direct, quantitative measure of the outcome, allowing the agent to evaluate and refine its manipulation strategies through physical feedback.

In this work, we present \textbf{\mbox{SAGE-PhyRUA}}, a framework that enables robot-use agents to develop precision manipulation and force-control skills through physical self-improvement. Our main contributions are threefold.
\begin{enumerate}[label=\textbf{\arabic*.},leftmargin=1.5em,itemsep=4pt,parsep=0pt,topsep=3pt]
\item \textbf{Interface for robot-use agents.} We develop a unified infrastructure that enables frontier models to directly control robots, operate scientific instruments, and access multimodal sensory feedback through programmatic interfaces. The same infrastructure supports human teleoperation and autonomous agent execution.
\item \textbf{Autonomous optical experiments.} We demonstrate agent control of three long-horizon tasks on an optical bench, spanning device pick-and-place, screw assembly, and single-mode fiber coupling. Using a general-purpose parallel-jaw gripper, the robot autonomously aligns the optical path by directly manipulating a manual adjustment knob without a dedicated actuator.
\item \textbf{Physical self-improvement.} We show how robot-use agents progressively acquire complex manipulation skills by diagnosing failures from physical feedback, revising executable code, and accumulating reusable skills across trials. The robot completes the pick-and-place sequence with fewer agent interventions and retains optical power close to the manual reference after releasing the knob.
\end{enumerate}
\clearpage

\section{Related Work}\label{sec:related}

\subsection{Robot-Use Agents}

A robot's interface shapes how an agent can act on feedback~\citep{grid2026agentic}. The agent can select a feasible skill and replan from its outcome~\citep{ichter2023saycan,huang2023inner}, or write programs that call perception and motion routines~\citep{liang2023cap,huang2023voxposer}. Recent systems let agents position a virtual gripper, control different manipulators through a shared interface, or access robot software from a terminal~\citep{hu2026via,bagherieh2026amp,chu2026openrua}. Controlled studies show that both the motion primitives and the scene geometry available to the agent affect manipulation performance~\citep{fu2026capx,wang2026justrua}.

Over long horizons, an agent must decide when to let a policy continue, retry a subtask, or move on~\citep{team2025gemini,zhang2026hvla,pieri2026plami}. Tracking how each action changes the scene helps the agent prepare for the next skill~\citep{xu2026baton,wang2026thea}. When to invoke the model also depends on the underlying policy~\citep{lai2026xharness}. In \mbox{SAGE-PhyRUA}, an operator and a coding agent can invoke the same skills. The agent can revise how a skill responds to contact and when it passes control to the next skill.

\subsection{Physical Self-Improvement}

Training can teach a model to predict end-effector poses~\citep{tang2026pear} or reduce the time it spends reasoning between actions~\citep{guo2026fastrua}. Coding agents can also improve the training procedure itself. ENPIRE revises policy training based on physical trials~\citep{xiao2026enpire}, while Cl{\'e}o builds a simulator and trains a policy in it~\citep{zhang2026cleo}.

When the agent writes executable skills, it can reuse a successful procedure directly or compose it with others~\citep{ge2026urai,gao2026kinex,zhang2026rats}. A central difficulty is identifying which part of the code caused a failure~\citep{chen2026controlled}. ASPIRE uses multimodal traces to diagnose failures and retain tested repairs~\citep{lu2026aspire}. COHERE draws on recurring failures across robots to expand a shared library~\citep{mao2026cohere}. Successful trials also yield new skills. RAX compiles sequences discovered through online exploration into programs for perception, planning, and control~\citep{huang2026rax}.

PyRUA-REAL evaluates programs without an online agent making decisions~\citep{wang2026pyrua}. AdaHVLA tracks whether code edits change behavior as predicted~\citep{tang2026adahvla}. Physical RSI~1.0 compares harness versions under common conditions~\citep{mmlab2026physical}. We trace how the agent turns a decision it made during a trial into a rule the robot can apply on its own. We then measure how often the agent still intervenes on the same task.

\subsection{Force Control in Precision Manipulation}

Force feedback guides insertion under tight tolerances~\citep{inoue2017assembly,noseworthy2025forge} and helps identify faults during screwdriving~\citep{manyar2026screwdriving}. ForceHarness regulates contact within a motion primitive and returns measurements derived from the force trace~\citep{sun2026forceharness}. In FORCA, a coding agent revises the controller using images and measurements of force and torque at the wrist~\citep{tan2026forca}.

Optical benches support scripted experiments and autonomous control~\citep{vaidya2026pico,lopez2026optics}. Prior work uses reinforcement learning to couple light into a fiber~\citep{richtmann2025optics} or dedicated tools to align optical components~\citep{uddin2026optics,choi2026optics}. In \mbox{SAGE-PhyRUA}, the gripper that places the mount also turns its manual knob. Pressure from the fingers can temporarily improve alignment. Measuring optical power after release tells the agent how much of the gain persists once that pressure is gone.
\clearpage

\begin{figure}[!t]
\centering
\includegraphics[width=\linewidth]{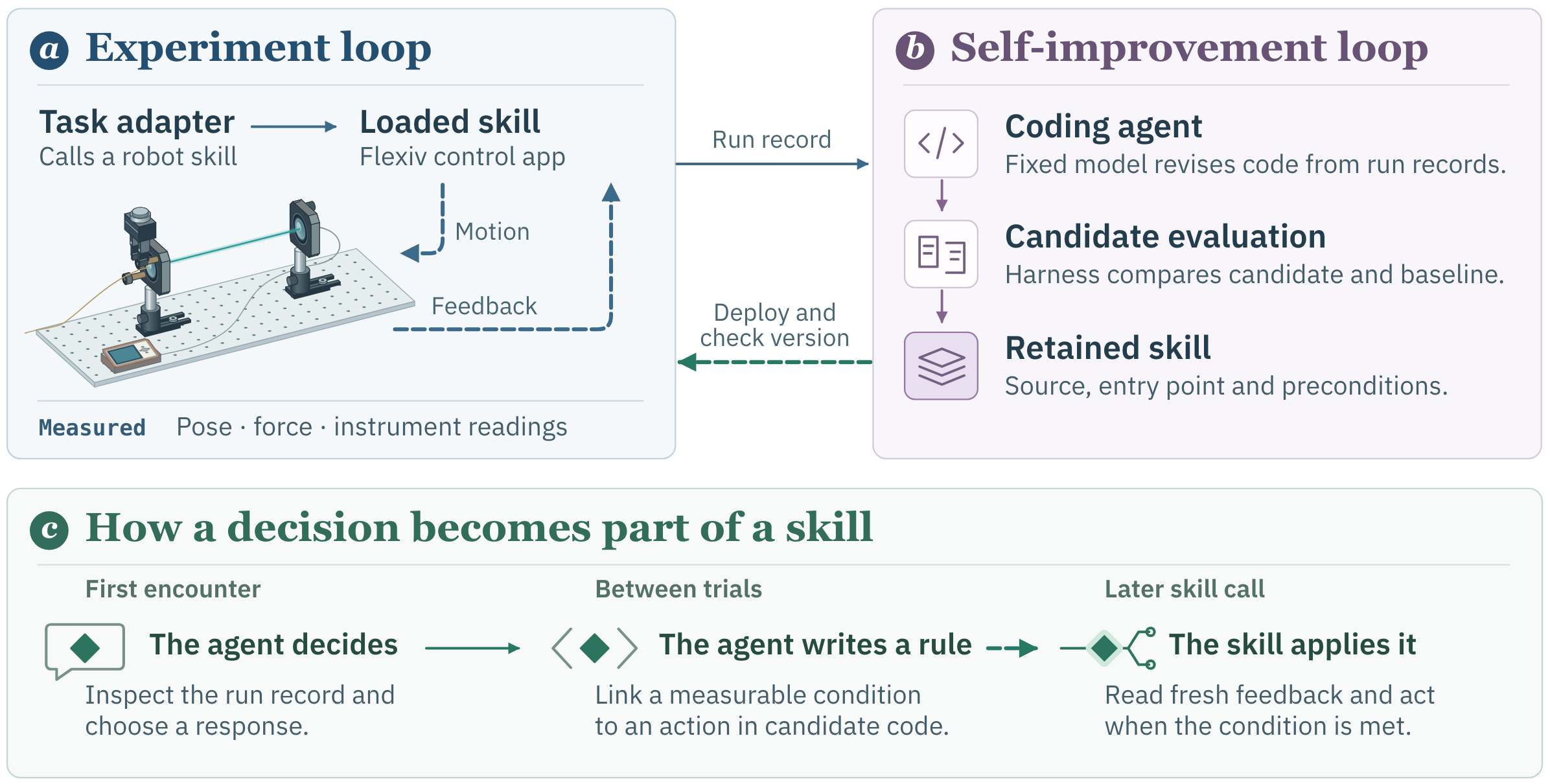}
\caption{\textbf{Overview of the \mbox{SAGE-PhyRUA} framework.} (a) The experiment loop executes manipulation skills using real-time sensory feedback. (b) In the self-improvement loop, the agent analyzes execution traces and revises the skill. The harness supports an optional offline comparison with the baseline. (c) A decision initially made by the agent is incorporated into an executable skill and reused in subsequent experiments.}
\label{fig:method}
\end{figure}

\section{The SAGE-PhyRUA Framework}\label{sec:method}

\mbox{SAGE-PhyRUA} is built around two tightly coupled feedback loops operating at different time scales (Figure~\ref{fig:method}). The \textbf{experiment loop} enables real-time interaction with the physical environment, while the \textbf{self-improvement loop} enables the agent to refine its manipulation capabilities across successive experiments. Executable skills bridge these two loops by translating the agent's reasoning into sensorimotor behaviors that can be executed in real time.

The framework consists of a coding agent, a programmatic agent--robot interface, and a harness that manages experimental execution, evaluation, and skill evolution. Together, these components enable the agent to conduct physical experiments and continuously improve the executable skills underlying its manipulation capabilities.

\subsection{Agent--Robot Interface}\label{sec:components}

We designed a unified programmatic interface that enables foundation models to interact with robots and scientific instruments through executable code. Through this interface, an agent can discover available capabilities and their parameter specifications, invoke manipulation skills, and monitor their execution. Each invocation provides structured feedback on execution progress and outcomes, allowing the agent to reason about the current physical state and determine its next action.

\mbox{SAGE-PhyRUA} supports both autonomous agent execution and human operation through a shared robot control system. The same manipulation skills can be invoked programmatically by an agent or interactively by a human operator through a web interface or a gamepad. The gamepad also enables direct teleoperation of the robotic arm and gripper, providing a convenient means of demonstrating motions, calibrating task configurations, and testing individual skills.

In our experiments, we used GPT-6 Astra in Codex as the underlying coding agent.

\subsection{Closed-Loop Physical Experimentation}\label{sec:execution}

Given a task objective and a set of constraints, the agent plans an experiment by composing available manipulation skills into a sequence of operations. A task adapter coordinates the execution of these skills, tracks task progress, and evaluates the physical outcome of each stage before proceeding to the next. For example, in device pick-and-place, the robot verifies that the object has been lifted off the bench before transporting it to the target location. This allows the execution of a long-horizon task to adapt to the actual state of the physical environment.

The agent implements feedback control within the manipulation skills. Depending on the phase of the operation, a skill uses observations such as wrist images, end-effector poses, or external forces to adjust motion and decide when to proceed. For instance, during screw assembly, the robot first visually aligns the screw with the mounting slot and then monitors axial force and insertion depth during descent. When the screw catches on the slot edge, the skill can retract to unload the tip, correct its lateral position, and retry insertion. These sensorimotor responses are executed directly within the skill, allowing the robot to react to physical interactions in real time without requiring additional language model inference.

Long-horizon manipulation tasks often involve unexpected physical interactions that interrupt execution. To support recovery, \mbox{SAGE-PhyRUA} maintains a persistent record of task progress, completed stages, and execution outcomes. When an interruption occurs, the system uses this record together with fresh sensory observations to determine how to resume execution. For instance, following an interruption during object transport, the robot verifies that the object remains securely grasped and reassesses the remaining trajectory before continuing. When the existing skills cannot resolve an unexpected situation, the agent intervenes to analyze the execution traces, diagnose the failure, and plan subsequent actions. Such interventions also provide opportunities for the agent to develop new skills and improve existing ones.

\subsection{Physical Self-Improvement}\label{sec:revision}

Physical self-improvement in \mbox{SAGE-PhyRUA} is driven by the agent's ability to reason about its own implementation in light of physical feedback. When an operation fails or falls short of the desired performance, the agent examines the execution traces alongside the corresponding source code to identify discrepancies between expected and observed behaviors. Based on these observations, the agent formulates hypotheses about the underlying causes and designs subsequent experiments to test them. When multiple explanations are plausible, the agent can actively modify experimental conditions or introduce additional measurements to distinguish between competing hypotheses.

Based on the insights gained from physical experiments, the agent directly modifies the executable code governing robot behavior. These modifications can range from adjusting control parameters and refining feedback mechanisms to developing entirely new manipulation skills and reorganizing existing ones into more complex procedures. In particular, the agent can translate successful interventions into reusable sensorimotor behaviors by encoding the conditions that triggered the intervention, the corresponding corrective actions, and the criteria for verifying their effectiveness. Over successive iterations, decisions that once required the agent's reasoning become embedded in the executable skills themselves, enabling the robot to handle increasingly complex situations autonomously.

The harness supports optional paired offline evaluation of a candidate skill against its baseline. In this mode, it compares both versions on the same test cases under identical conditions, using the same metrics. It selects the candidate only if all constraints hold, at least one metric improves on one case, and no metric worsens on any declared case. Before a robot trial, the harness can verify which version is loaded. Measurements from the trial determine whether the physical task succeeded and guide the next revision.

\begin{table}[!t]
\caption{Information retained across experiments.}
\label{tab:memory}
\centering
\renewcommand{\arraystretch}{1.3}
\begin{tabularx}{\linewidth}{@{}>{\raggedright\arraybackslash}p{.208\linewidth}>{\raggedright\arraybackslash}p{.375\linewidth}>{\raggedright\arraybackslash}X@{}}
\toprule
\textbf{Persistent information} & \textbf{Contents} & \textbf{Role in subsequent execution} \\
\midrule
\textbf{Task progress} & Completed stages, intermediate states, and execution outcomes & Resuming interrupted tasks from previously verified stages \\
\addlinespace[9pt]
\textbf{Experimental experience} & Physical observations, failure diagnoses, hypotheses, and evaluation results & Informing subsequent experiments and implementation revisions \\
\addlinespace[9pt]
\textbf{Reusable skills} & Executable implementations, parameter specifications, evaluation records, and conditions of use & Reusing and composing previously developed capabilities \\
\bottomrule
\end{tabularx}
\end{table}

\subsection{Skill Accumulation and Reuse}\label{sec:reuse}

An important property of \mbox{SAGE-PhyRUA} is its ability to accumulate experience across experiments. The framework maintains three complementary forms of persistent information: task progress, experimental experience, and reusable skills (Table~\ref{tab:memory}).

When planning a new experiment, the agent can retrieve relevant experience, inspect previously developed skills, and adapt them to the current task. Existing skills can be composed into longer manipulation sequences, extended to accommodate new physical conditions, or further refined through additional experiments. For each skill registered for reuse, the harness records the selected code version, its entry point, the conditions for calling it, and the evaluation that led to its selection. Before resuming a task, the robot checks the current physical state against those conditions.

Through this process, improvements acquired in individual experiments become persistent capabilities available to future tasks. As the skill repertoire expands, the agent can devote more of its reasoning to unfamiliar situations and higher-level experimental planning, while previously acquired skills handle increasingly complex physical interactions autonomously.

\section{Precision Manipulation Tasks and Experimental Setup}\label{sec:setup}

The three tasks share a bench and a gripper. The robot must lift a device against magnetic resistance, guide a partly hidden screw into a threaded hole, and turn a knob without disturbing the optical alignment.

\subsection{Hardware and Workspace}

\begin{figure}[!t]
\centering
\includegraphics[width=.495\linewidth]{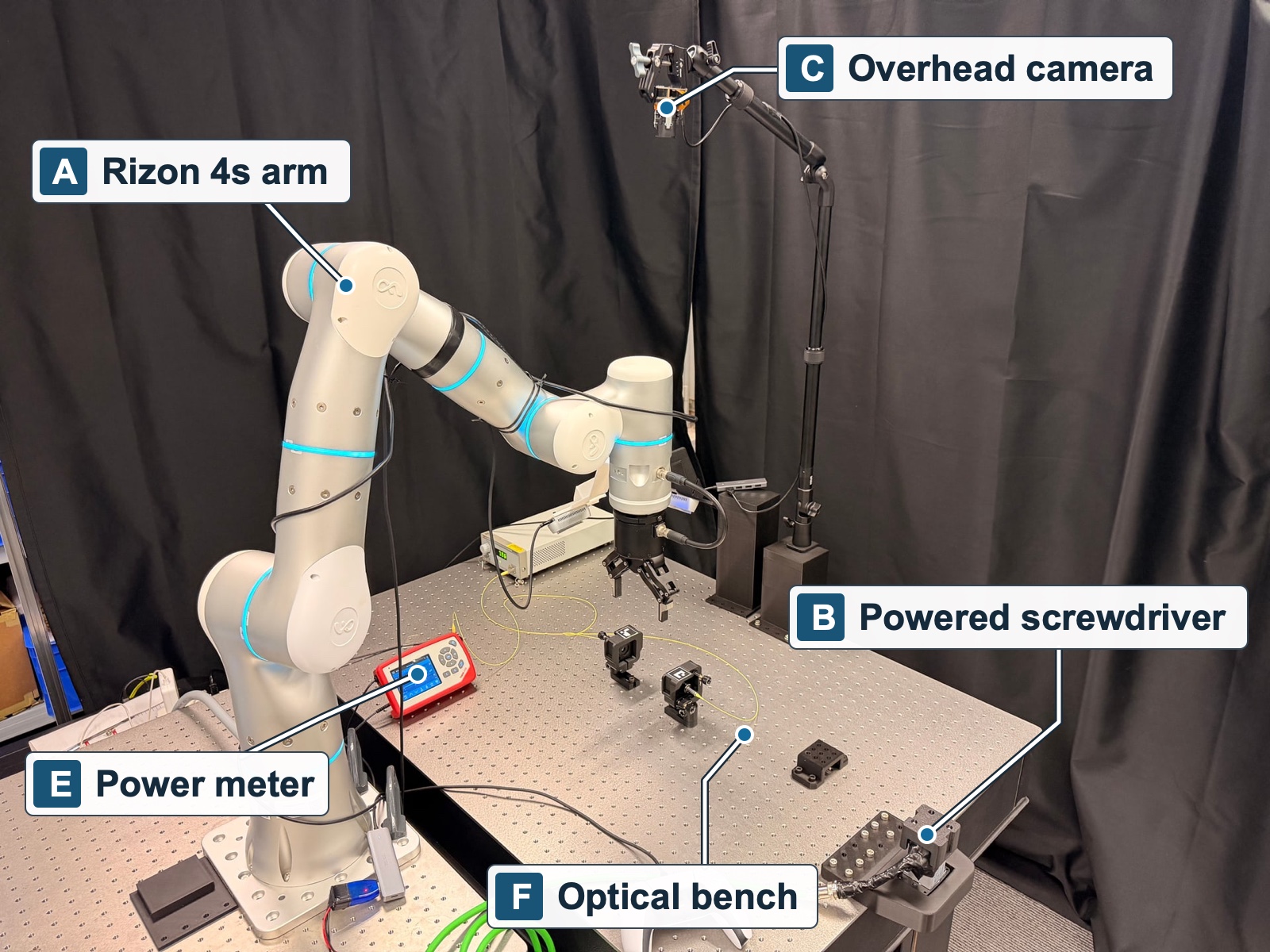}\hfill
\includegraphics[width=.495\linewidth]{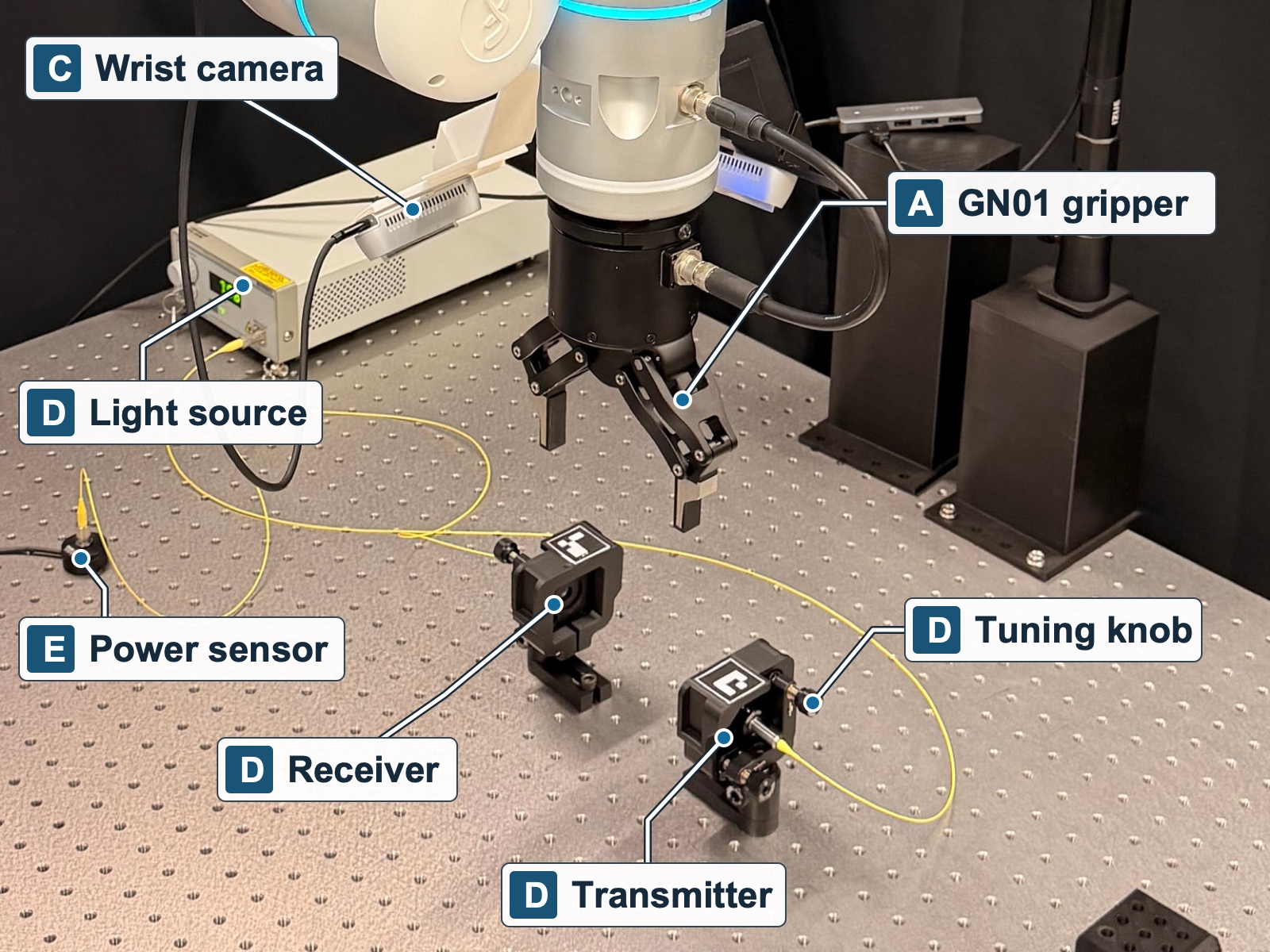}
\caption{The optical bench (left) and the gripper above the two mounts (right). Labels A--F correspond to the equipment in Table~\ref{tab:equipment}.}
\label{fig:workcell}
\end{figure}

A seven-axis Flexiv Rizon 4s arm carries a Flexiv GN01 gripper. Its fingers grasp the housings for transport, hold a powered screwdriver for assembly, and turn the rear adjustment knobs directly (Figure~\ref{fig:workcell}). Two wrist cameras guide pickup and slot entry. A meter at the receiver measures optical power during adjustment and after release. Table~\ref{tab:equipment} lists the grip targets, driver settings, and sensor specifications.

The skills read the tool center point (TCP) pose, finger separation, gripping force, and end-effector force and torque in world coordinates. Gripping force and external load play different roles. The fingers need enough normal force to transmit torque to the knob. At the same time, the arm must move to relieve lateral force on the mount.

\begin{table}[!t]
\caption{Equipment and operating settings for the three tasks.}
\label{tab:equipment}
\centering
\linespread{1.2}\selectfont
\renewcommand{\arraystretch}{1.3}
\begin{tabularx}{\linewidth}{@{}>{\raggedright\arraybackslash}p{.205\linewidth}>{\raggedright\arraybackslash}p{.325\linewidth}>{\raggedright\arraybackslash}X@{}}
\toprule
\textbf{Component} & \textbf{Equipment} & \textbf{Experimental setup} \\
\midrule
\textbf{A} Arm and gripper & Flexiv Rizon 4s with a GN01 gripper and six-axis force and torque feedback & The driver grip target is 15~N. The knob grip target was 3~N in R32 of fiber coupling. \\
\addlinespace[10pt]
\textbf{B} Assembly tool & Powered screwdriver with speed, torque, and motor status feedback & The search speed is $-30$~rpm. The tightening threshold is 100 counts on the driver's torque scale (0.1\% per count). \\
\addlinespace[10pt]
\textbf{C} Vision & RealSense D435i for pickup, D435 for slot entry, and an overhead camera & The wrist cameras are configured for $640\times480$ pixels at 30 frames per second. Each housing carries a 26~mm fiducial marker. \\
\addlinespace[10pt]
\textbf{D} Source and optics & Thorlabs S1FC780 source, CFS11-780F collimators, and KM100T mounts & The 785~nm source has a specified minimum full output of 10~mW. Rear knobs adjust the two mounts. \\
\addlinespace[10pt]
\textbf{E} Received power & Thorlabs PM100D3 meter and S121C silicon photodiode sensor & The sensor covers 500~nW to 500~mW. The reader defaults to one sample every 0.2~s. \\
\addlinespace[10pt]
\textbf{F} Workspace & Optical bench with two mounts and a screwdriver rack & TCP placement targets are 150~mm apart along the world $Y$ axis. \\
\bottomrule
\end{tabularx}
\end{table}

\clearpage
\begin{figure}[!t]
\centering
\includegraphics[width=\linewidth]{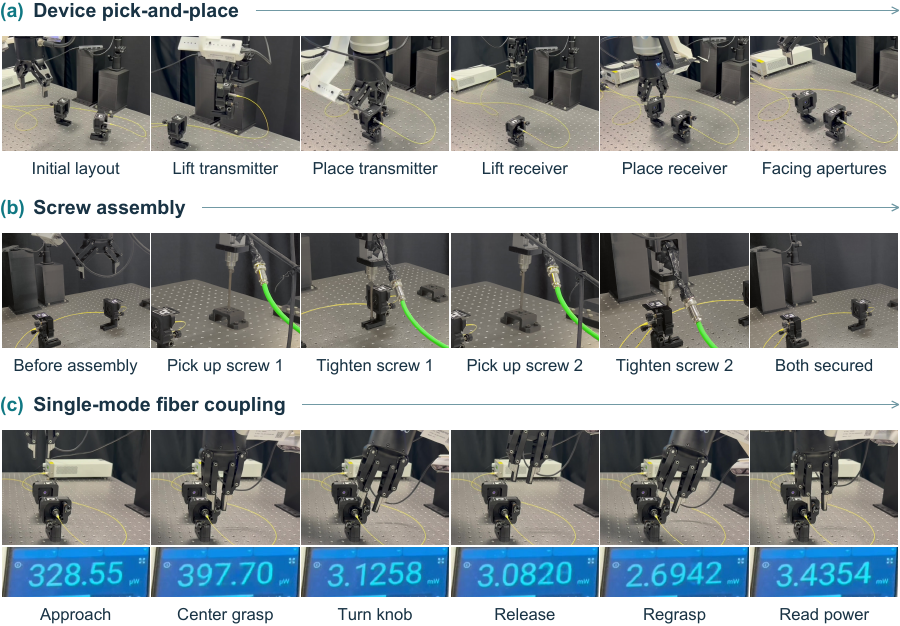}
\caption{\textbf{Three tasks on the optical bench.} Each row follows one demonstration. The meter in (c) shows instantaneous power in each frame, in $\mu$W for the first two readings and mW thereafter.}
\label{fig:tasks}
\end{figure}

\subsection{Task Setup}\label{sec:tasks}

\paragraph{Device pick-and-place}
The robot moves the transmitter first, then the receiver (Figure~\ref{fig:tasks}a). It uses a marker on each housing to align its fingers with narrow grooves to within millimeters, even under partial occlusion. Once the magnetic base clears the bench, the arm turns the device while keeping the fiber slack. Both devices must stand securely with their apertures facing each other.

\paragraph{Screw assembly}
For each mount, the robot picks up the driver and a screw, then guides the screw into the slot (Figure~\ref{fig:tasks}b). Inside the slot, the tip can still rest beside the threaded hole. The robot uses force and depth to find the hole, tightens the screw, checks that the driver has stopped, then withdraws and returns it to the rack. It grasps the driver from the opposite side for the second mount.

\paragraph{Single-mode fiber coupling}
From a taught pose, the gripper centers on a rear knob (Figure~\ref{fig:tasks}c). The robot turns the knob to couple the free-space beam into the receiver's single-mode fiber. Power readings guide the search as the robot regulates external contact forces on the order of 1~N at the mount. It relieves pressure on the mount and measures power after release.

\subsection{Experimental Protocol and Evaluation}\label{sec:protocol}

We report 22 pick-and-place, 35 assembly, and 51 single-mode fiber coupling rounds. Each series has its own numbering. A round groups all attempts, retries, and resumptions under one task goal. Experimenters set goals and constraints, taught reference poses, and reset the apparatus as needed. The agent revised skill code, parameters, and call sequences across rounds. We assessed what the robot completed using execution records and experimenter confirmations (Section~\ref{sec:results}).
\clearpage

\begin{figure}[!t]
\centering
\begin{minipage}[c]{.283\linewidth}
  \centering\small\textbf{After closure}\par\vspace{3pt}
  \includegraphics[width=\linewidth]{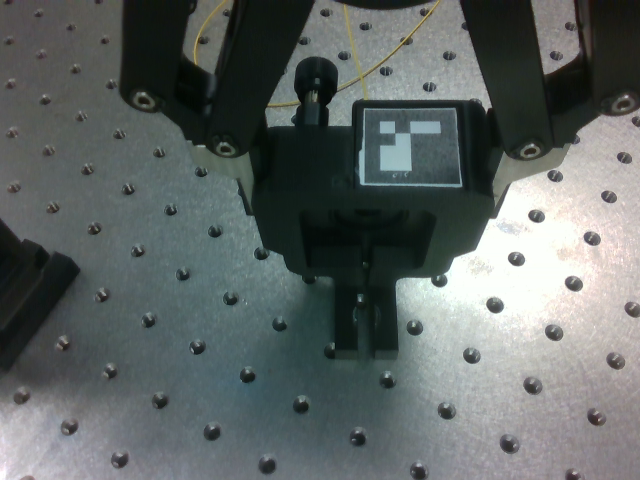}
\end{minipage}\hfill
\begin{minipage}[c]{.283\linewidth}
  \centering\small\textbf{After lift}\par\vspace{3pt}
  \includegraphics[width=\linewidth]{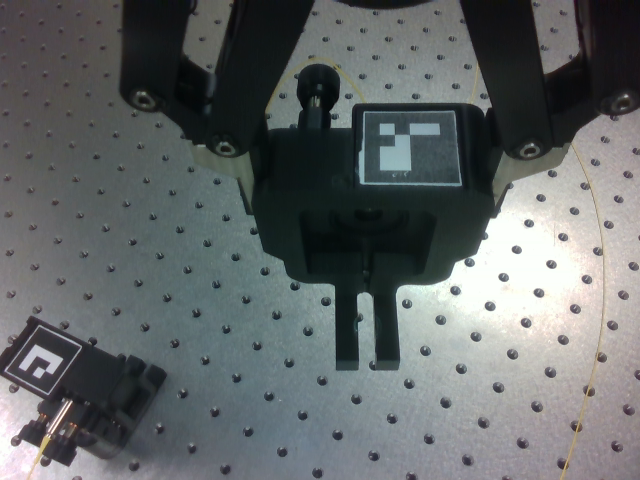}
\end{minipage}\hfill
\begin{minipage}[c]{.401\linewidth}
  \centering\small
  \textbf{Height in the robot base frame}\par\vspace{3pt}
  \renewcommand{\arraystretch}{1.22}
  \begin{tabular*}{\linewidth}{@{\extracolsep{\fill}}lrr@{}}
    \toprule
    & TCP (mm) & Tag (mm)\\
    \midrule
    After closure & 86.15 & 65.41\\
    After lift & 234.52 & 213.26\\
    \addlinespace[1pt]
    \textbf{Rise} & \textbf{148.37} & \textbf{147.85}\\
    \bottomrule
  \end{tabular*}\par\vspace{3pt}
  \textcolor[HTML]{126F60}{\textbf{Difference in rise\quad 0.52 mm}}
\end{minipage}
\par\medskip
\includegraphics[width=\linewidth]{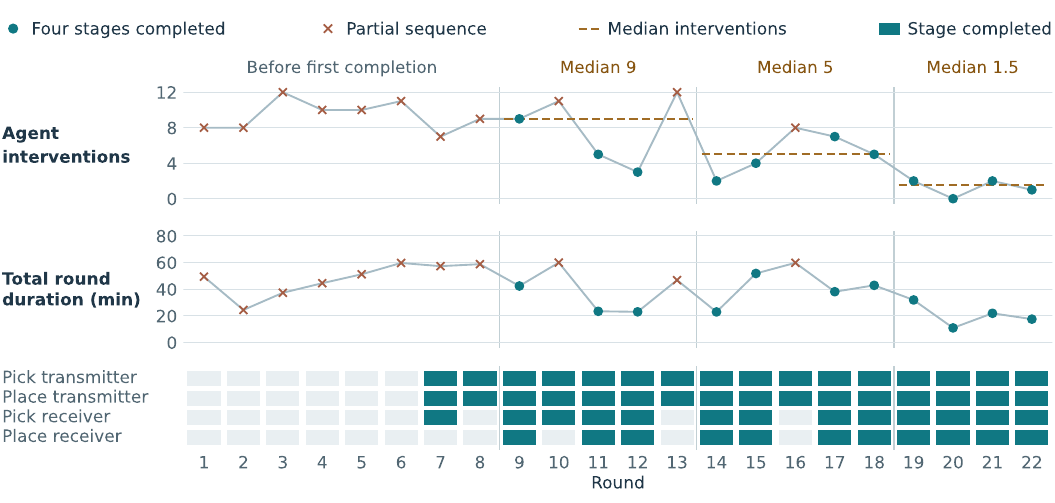}
\caption{\textbf{Lift-off verification and progress across rounds.} Times include diagnosis and revision, excluding downtime. We reconstructed some intervention counts from logs.}
\label{fig:handling}
\end{figure}

\section{Experimental Results}\label{sec:results}

How do revisions to the skills change what the robot can accomplish on the bench?

\subsection{Device Pick-and-Place}\label{sec:handling}

The first complete round (R9) took 42.4~min and required \textbf{nine agent interventions}. R22 took 17.5~min and required \textbf{one intervention}. We count agent decisions that change execution, such as rerouting the arm. Routine calls, status queries, and recovery within a skill are excluded. We track human assistance separately.

\paragraph{Verifying lift-off}
The fingers could slide upward while the magnetic base stayed on the bench. The agent revised the pickup skill to compare gripper and marker motion in the robot's base frame. The TCP must rise more than 6~mm and the two displacements must agree within 3~mm. In Figure~\ref{fig:handling}, the TCP rose 148.37~mm and the marker rose 147.85~mm, a difference of 0.52~mm.

\paragraph{Resuming placement}
After a stop, the revised skill uses the pickup record and a fresh wrist image to verify that the robot still holds the device. It checks the pose, finger opening, and gripping force before reassessing the remaining path. This lets the robot resume without repeating the pickup.

Across complete and partial rounds, median interventions fell from 9 in R9--R13 to 5 in R14--R18 and 1.5 in R19--R22. All four rounds in R19--R22 were complete. In R20, four skill calls completed the sequence in 10.9~min with no recorded agent intervention or operator feedback.
\clearpage

\begin{figure}[!t]
\centering
\includegraphics[width=.91\linewidth]{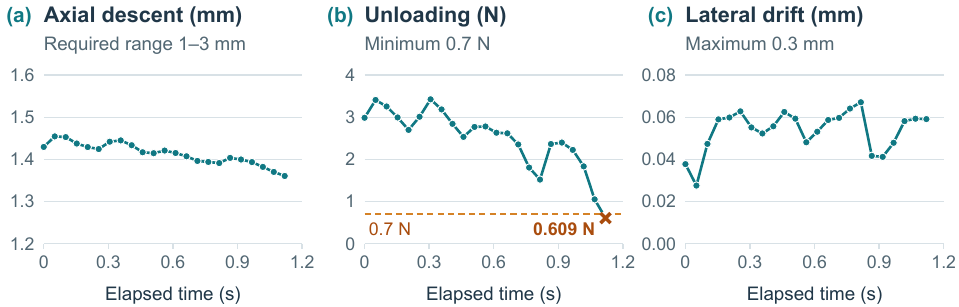}
\caption{\textbf{Axial load rises as the driver stops.} In the final two samples, descent changed from 1.370 to 1.361~mm as unloading fell from 1.053 to 0.609~N, below the 0.7~N threshold for a direct handoff.}
\label{fig:handoff}
\end{figure}

\begin{figure}[!t]
\centering
\includegraphics[width=\linewidth]{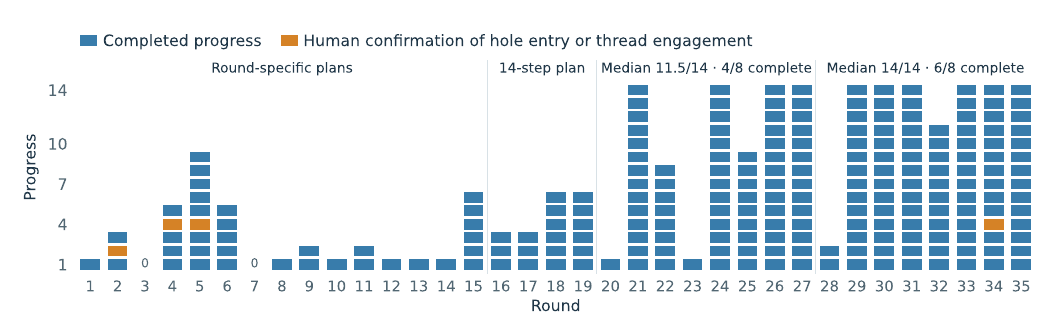}
\caption{\textbf{Consecutive steps completed from the start of each round.} We scored R1--R15 against their own plans and R16--R35 against a common sequence of seven steps per mount. Orange marks operator confirmation of hole entry or thread engagement.}
\label{fig:assembly}
\end{figure}

\subsection{Screw Assembly}\label{sec:assembly}

By revising code after failed attempts, the agent developed a skill that uses end-effector force to find a threaded hole and decide when to tighten, without training a task-specific policy.

\paragraph{From slot entry to hole entry}
The slot hid the tip. In R4 the screw descended, but the load dropped too little to trigger tightening. An operator confirmed thread engagement. In R17 the load rose as the driver stopped, and the robot withheld tightening.

\paragraph{Checking contact through the stop}
Once contact stabilizes, the skill records the TCP height and mean axial load. It pauses the spiral when the TCP descends 1--3~mm and the load drops by at least 0.7~N. If both conditions persist for 150~ms, it checks that lateral drift is at most 0.3~mm. Direct handoff requires all three conditions in one sample after the driver stops.

In an offline replay of a separate stop (Figure~\ref{fig:handoff}), the first 22 samples passed all three checks. Only the force check failed at sample 23. The skill can hold position and recheck entry without repeating the spiral.

\paragraph{Fastening both mounts}
In R27 the robot verified hole entry on both mounts from sensor readings. It tightened each screw to the torque threshold and checked for motor stop (within $\pm5$~rpm, no alarm) before withdrawal. It returned the driver after each mount and reversed its grasp for the second.

We recorded 14/14 steps in 4 of 8 rounds in R20--R27 and 6 of 8 in R28--R35 (Figure~\ref{fig:assembly}). These totals include rounds with operator confirmation or hands-on assistance. In R30 an operator helped before slot entry. In R35 the experimenter confirmed completion.
\clearpage

\begin{figure}[!t]
\centering
\resizebox{\linewidth}{!}{\begin{tikzpicture}[x=1bp,y=1bp,font=\rmfamily\fontsize{8.5}{8.7}\selectfont,every node/.style={inner sep=0,align=center}] \path[use as bounding box] (0,0) rectangle (506.16,229.68); \definecolor{ink}{HTML}{203748}\definecolor{win}{HTML}{107883}\definecolor{diagpt}{HTML}{84949F}\definecolor{miss}{HTML}{526773}\definecolor{ruleline}{HTML}{D8E1E6}\definecolor{refline}{HTML}{986324}\color{ink} \foreach \n in {0,1,2,3,4}{\draw[ruleline,line width=.5bp] (42,{44.88121+37.34218*\n}) -- (495,{44.88121+37.34218*\n});\node[anchor=east,text=miss] at (39,{44.88121+37.34218*\n}) {\n};} \draw[ruleline] (334.49,30.32)--(334.49,197.98); \node[rotate=90] at (25,106){Post-release power (mW)}; \node at (268.52,14){Round}; \foreach \r in {1,5,10,15,20,25,30,35,40,45,51}{\node[text=miss] at ({39.812+8.79637*\r},24){\r};} \draw[refline,line width=.85bp,dash pattern=on 3.4bp off 1.7bp] (42,175.58)--(495,175.58); \node[anchor=west,text=refline] at (48.6,183.6){Manual reference $\approx$ 3.5 mW}; \foreach \a/\b/\c/\h/\t in {46.41/85.99/66.20/132.64/{Grasp and\\measure},90.39/129.98/110.18/98.65/{Budget for\\release},134.37/191.55/162.96/132.64/{Resume a\\bounded turn},195.95/217.94/206.94/98.65/{Recenter and\\re-enter},222.34/297.11/259.72/132.64/{Recover after\\a stop},301.50/323.50/312.50/98.65/{Verify after\\release}}{\draw[diagpt,line width=.55bp] (\a,60.56)--(\a,58.32)--(\b,58.32)--(\b,60.56);\draw[diagpt!65,line width=.5bp] (\c,58.32)--(\c,\h);\node[anchor=south] at (\c,{\h+2}){\t};} \draw[win,line width=.95bp] (347.685,90.6055)-|(365.278,132.4362)-|(391.667,158.2354)-|(400.463,172.697)-|(444.445,172.8276)-|(462.038,174.3502)--(488.427,174.3502); \foreach \p in {(57.405,44.8787),(66.201,44.8777),(74.998,45.1075),(92.590,46.6872),(101.387,45.7727),(110.183,45.5199),(118.980,45.4302),(127.776,45.2454),(136.572,45.1163),(145.369,45.0991),(154.165,45.0803),(162.961,45.0745),(171.758,45.0824),(180.554,45.078),(189.351,45.0682),(198.147,50.0996),(206.943,50.0456),(215.740,48.7892),(224.536,47.8298),(233.332,47.467),(242.129,47.1258),(250.925,47.1556),(259.722,47.1202),(268.518,47.1341),(277.314,47.1756),(286.111,47.2359),(294.907,47.163),(303.703,47.1946),(312.500,48.4439),(330.092,65.8247),(21.5,211)}{\fill[diagpt] \p circle (1.625bp);} \foreach \p in {(338.889,46.0765),(374.074,68.4285),(382.871,157.2455),(409.260,165.8146),(418.060,94.6632),(426.853,120.566),(453.242,136.2116),(470.834,159.1578),(479.631,137.0427),(77.5,211)}{\draw[miss,fill=white,line width=.8bp] \p circle (1.85bp);} \foreach \p in {(347.685,90.6055),(365.278,132.4362),(391.667,158.2354),(400.463,172.697),(435.649,168.9068),(444.445,172.8276),(462.038,174.3502),(488.427,170.7346),(140,211)}{\fill[win] \p circle (2.25bp);} \foreach \x in {48.609,83.794,321.296,356.482}{\draw[miss,line width=1.15bp] (\x,35.17)++(-1.85,0)--++(3.7,0);} \draw[win,line width=.6bp] (347.685,90.6055)--(364,86.5) (462.038,174.3502)--(438,184.5); \node[win,fill=white,inner sep=1.2bp,font=\rmfamily\bfseries\fontsize{8.3}{9}\selectfont] at (389,81.2){R35 $\cdot$ 1.224 mW}; \node[win,fill=white,inner sep=1.2bp,font=\rmfamily\bfseries\fontsize{8.3}{9}\selectfont] at (425,190){R48 $\cdot$ 3.467 mW}; \draw[miss,line width=1bp] (181,211)--(185,211);\draw[win,line width=.95bp] (323,211)--(332,211); \foreach \x/\t in {28/{Diagnostic},84/{Did not pass},146/{Passed},190/{No valid post-release measurement},335/{Best passing mean}}{\node[anchor=west,font=\rmfamily\fontsize{7.6}{9}\selectfont] at (\x,211){\t};} \end{tikzpicture}}
\caption{\textbf{Skill development and mean post-release optical power.} Brackets mark skill development. Gray dots show diagnostic readings through R33, including unstable near-zero readings in R2 and R3. Dashes indicate rounds with no valid post-release measurement. From R34, the step line tracks the highest mean among passing rounds.}
\label{fig:optical}
\end{figure}
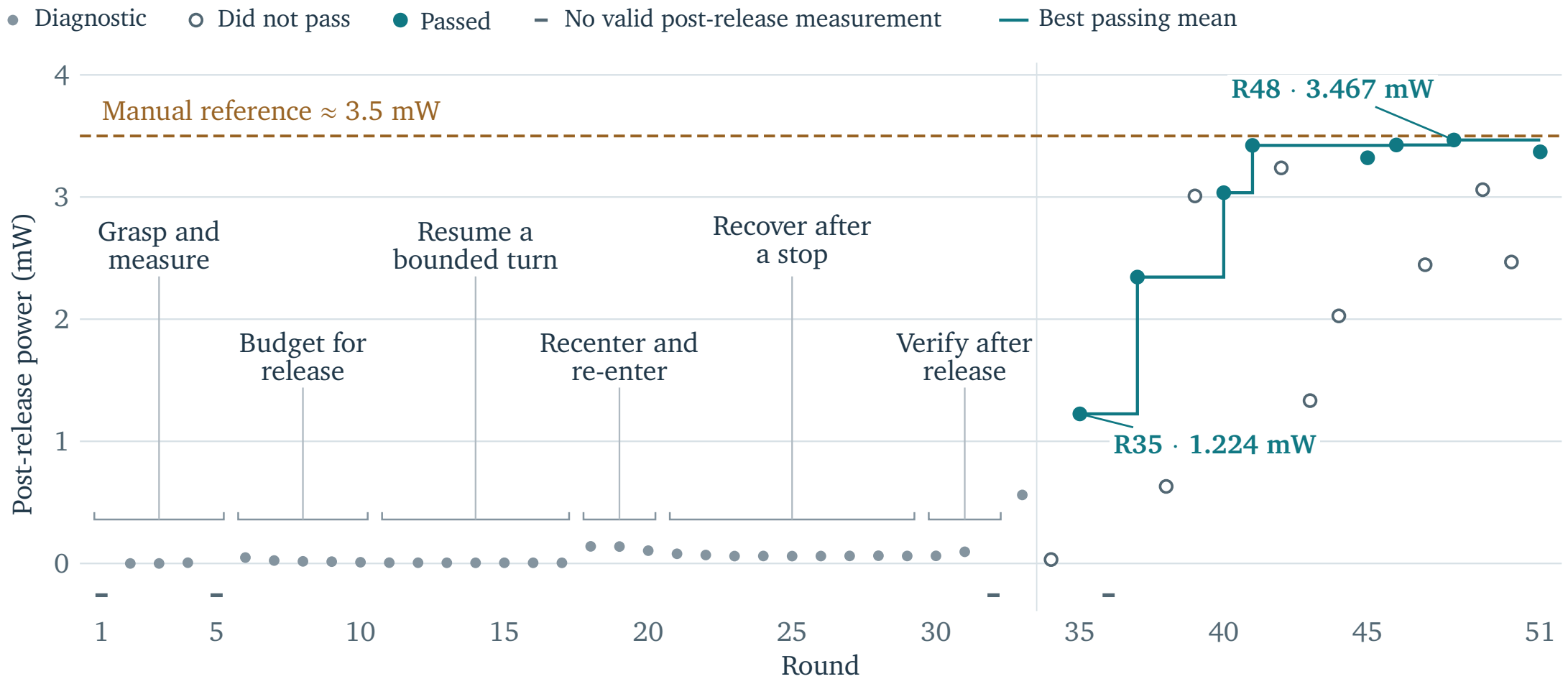

\subsection{Single-Mode Fiber Coupling}\label{sec:tuning}

With the same parallel-jaw gripper used for the other two tasks, the robot autonomously aligned the optical path by turning a manual adjustment knob. Mean optical power after release rose from \textbf{1.224~mW} in the first successful round (R35) to \textbf{3.467~mW} in the best round (R48), close to the manual reference of approximately 3.5~mW (Figure~\ref{fig:optical}).

\paragraph{Power under load and after release}
Pressure from an off-center grasp can temporarily improve optical alignment. In R31 the receiver measured an average of 1.26~mW while the gripper held the knob and just 0.0954~mW after release. Optimizing the reading under load could lead the robot to a setting that lost most of its apparent gain as soon as the fingers opened.

\paragraph{Learning to pause and resume}
Over the first 32 rounds the agent developed a compliant grasp that used force feedback to center the fingers on the knob. It bounded each turn and recorded the TCP angle so the robot could resume after an interruption. After an unexpected load interrupted R24, the agent added a pause for the meter to sample while the gripper held still. The robot reused this step in R25 and R26.

\paragraph{Returning to a peak and releasing the knob}
The agent used post-release measurements to refine grasp centering, peak search, and unloading. The skill pairs each power reading with the TCP angle about the world $Y$ axis. During search, it computes rolling means over the past second using at least four samples. It saves the mean angle of the eligible window with the highest mean power. After the rolling mean rises above its initial value, the robot returns to the saved angle when the mean falls from its peak by more than the configured threshold. It then relieves force on the mount while keeping its grip. After the fingers open, the meter takes fresh samples.

\paragraph{Retained power}
In some rounds an operator reset the alignment before the initial measurement. Goals varied from exceeding a specified power to returning to a detected peak and retaining the gain after release. Across R34--R51, 17 of 18 rounds yielded a final measurement and eight passed review. R40 was the first passing round above 3~mW. In R41 the robot retained 3.423~mW with no recorded intervention. In R48 the agent assisted with release, and the experimenter accepted the result of 3.467~mW averaged over 25 samples.
\clearpage

\begin{figure}[!t]
\centering
\includegraphics[width=\linewidth]{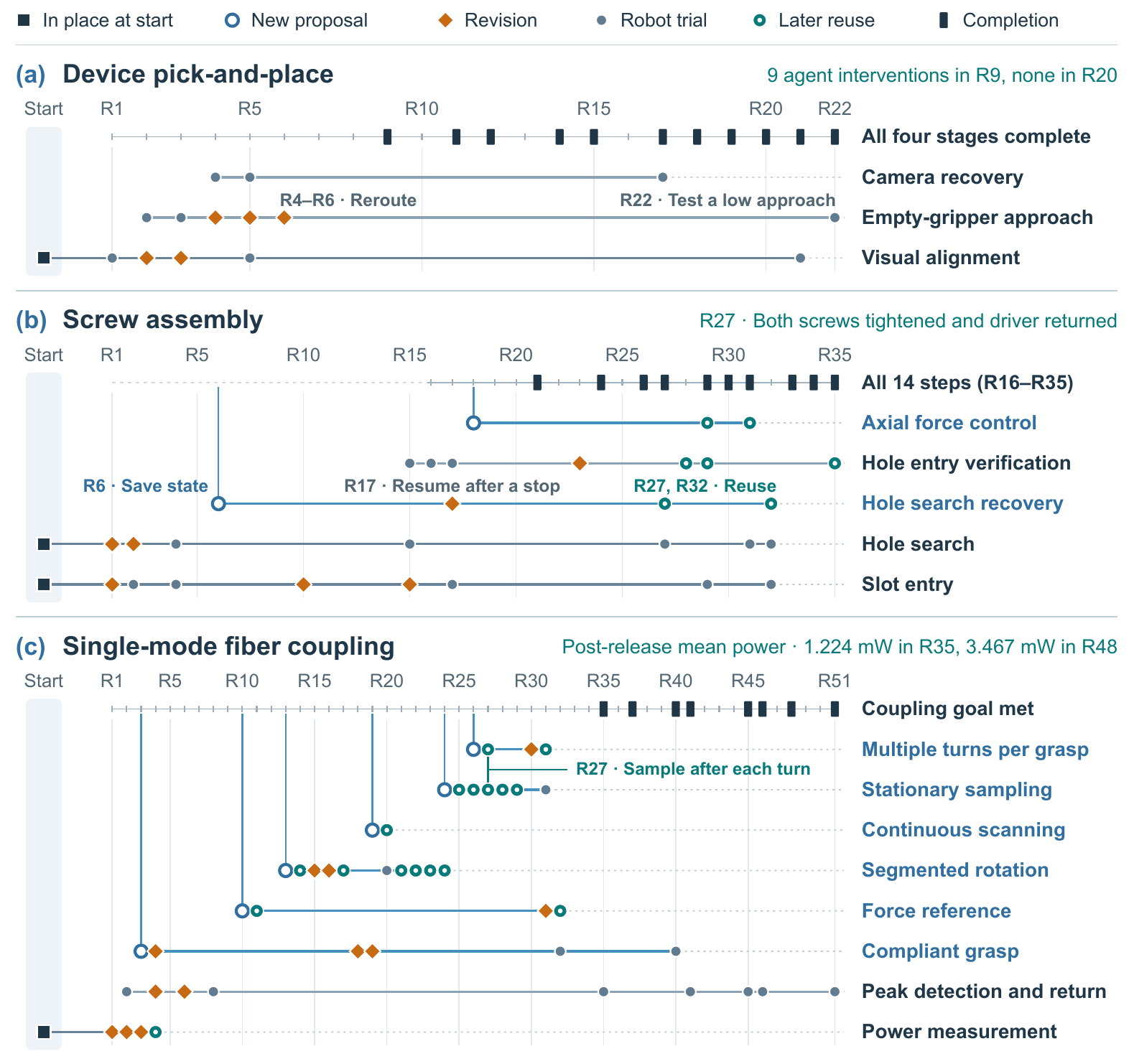}
\caption{\textbf{Skill evolution across tasks.} Squares mark existing skills. Each row traces selected events. Dark bars mark completion under the criteria in Sections~\ref{sec:handling}--\ref{sec:tuning}, including assisted assembly rounds. Layout inspired by Figure~A1 of \citet{mao2026cohere}.}
\label{fig:skill-evolution}
\end{figure}

\subsection{How Skills Accumulated Across Rounds}\label{sec:evolution}

The agent built on skills already in place (Figure~\ref{fig:skill-evolution}). In pick-and-place, it could align the fingers visually from the start. It revised the approach path in R4--R6. The robot completed all four stages without agent intervention in R20 and tested a lower approach to the receiver in R22.

In assembly, the agent replaced a timed attempt at thread engagement with a spiral search in R1. It added a way to save progress in R6 and revised the skill in R17 to resume the unsearched path. The robot reused this recovery in R27 and R32. It verified hole entry on the receiver both times. In R32, axial travel reached its limit before tightening was complete.

For single-mode fiber coupling, the agent extended the meter interface to sample between turns. In R27 the gripper made two small rotations in one grasp and paused to sample after each. The robot first met a coupling goal in R35.
\clearpage

\section{Lessons from Physical Self-Improvement}\label{sec:lessons}

\paragraph{Agentic robotics is particularly well suited to precision manipulation}
The agent combined \emph{exploratory reasoning} across trials with \emph{deterministic execution} during contact. It could try new strategies while specifying exactly how the robot should respond to changes in force and position. Replaying the driver stop (Figure~\ref{fig:handoff}) isolates the force check that prevented a direct handoff and lets the agent test a change to that rule.

\paragraph{Physical self-improvement enables cumulative skill development}
A failed assembly attempt could still yield a reusable recovery procedure (Figure~\ref{fig:skill-evolution}). Once the robot could resume a search, the agent could focus on the next problem, such as following the screw as it advanced.

\paragraph{Human knowledge still matters}
A taught pose gave the gripper a starting point for approaching the knob, and an experimenter supplied a power-drop threshold for reversing the search. The agent then used post-release measurements to refine how the gripper centered on the knob and relieved pressure on the mount. How much of this initial guidance could an agent derive from physical experiments on its own?

\section{Limitations and Future Directions}\label{sec:limitations}

\paragraph{Defensive behavior and excessive constraints}
The agent sometimes overthought a failure and added checks that interrupted the very motion needed to diagnose it. Stopping at every small dip in power, for example, makes it harder to distinguish a fluctuation from a peak. The agent could replay earlier searches to identify redundant checks and test whether a simpler skill still catches the original failures.

\paragraph{The exploration--exploitation trade-off}
When should an agent refine a skill, and when should it try another strategy? If gains from a better peak search repeatedly vanish on release, testing a new grasp may be more productive. The agent could use past post-release measurements to weigh the likely gain against the time and hardware wear of another trial.

\paragraph{Non-monotonic capability development}
A code revision that fixes one failure can introduce another. A stricter lift-off check, for instance, could detect a device left on the bench yet reject a successful pickup when the camera view is partly occluded. The comparison in Section~\ref{sec:revision} can reveal this trade-off only if the tests cover both cases. Adding past successes and failures to a growing set of regression tests could help the agent preserve existing capabilities as it develops new ones.

\section{Conclusion}\label{sec:conclusion}

In \mbox{SAGE-PhyRUA}, the agent revised its code in response to physical feedback, turning decisions about lift-off, recovery, and tightening into reusable skills. The agent intervened nine times in the first complete pick-and-place round and once in R22. In single-mode fiber coupling, the robot used the same gripper to turn a manual knob. Mean power after release reached 3.467~mW, close to the manual reference of approximately 3.5~mW. These results show how an agent can develop precision manipulation and force-control skills through repeated experiments.

\clearpage
\begingroup
\small
\raggedright\setlength{\bibsep}{5pt plus 1pt minus 1pt}
\bibliographystyle{abbrvnat}
\bibliography{references}
\endgroup
\end{document}